\documentclass[conference]{IEEEtran}
\IEEEoverridecommandlockouts
\usepackage{cite}
\usepackage{amsmath,amssymb,amsfonts}
\usepackage{amsthm}
\usepackage{algsimple}

\usepackage{graphicx}
\usepackage{booktabs}
\usepackage{textcomp}
\usepackage{xcolor}
\usepackage[hidelinks]{hyperref}

\graphicspath{{figures/}}

\newtheorem{proposition}{Proposition}

\title{Decoupling Temporal Memory from Representational Width in Vector-Symbolic Computing via Legendre Memory}

\author{
\IEEEauthorblockN{
Ryozo Masukawa\IEEEauthorrefmark{1},
Hyunwoo Oh\IEEEauthorrefmark{1},
Sanggeon Yun\IEEEauthorrefmark{1},
SungHeon Jeong\IEEEauthorrefmark{1},
Haleh Alimohamadi\IEEEauthorrefmark{2},
Mohsen Imani\IEEEauthorrefmark{1}}
\IEEEauthorblockA{
\IEEEauthorrefmark{1}Department of Computer Science,
\IEEEauthorrefmark{2}Department of Systems Biology\\
University of California, Irvine, CA, USA\\
\{rmasukaw,hyunwooo,sanggeoy,sungheoj,h.alimohamadi,m.imani\}@uci.edu}
}

\begin{document}
\maketitle

\begin{abstract}
Reservoir computing fixes a recurrent network and trains only its readout, and
hyperdimensional computing (HDC) recasts that reservoir as a single wide vector
updated by permutation. Both tie temporal depth to representational width: an
echo state network's memory capacity is bounded by its reservoir size, and a
cyclic shift on $D$ registers wraps after $D$ steps, so widening the vector is
the only way to remember further back. We introduce \textsc{LegHD}, which
replaces the permutation recurrence with the memory cell of a Legendre Memory
Unit (LMU), so that the
window $\theta$ and order $d$ govern what is retained while $D$ independently
governs noise robustness. The reservoir is closed form and stores \emph{zero}
parameters against $d^2{+}d$ for a random echo state network, and the readout is
a single-pass bundling with no ridge solve. At matched state width the Legendre
basis beats the better random basis in $20/20$ configurations (mean $+0.144$).
Clean accuracy moves $+0.082$ along $d$ but only $+0.015$ along $D$, while
stored-weight bit flips amplify the dependence on $D$ by $2.45\times$. Across
four real streams \textsc{LegHD} leads by $+0.161$ to $+0.385$ (mean $+0.266$)
at one untuned setting. Because the similarity averages the $d$ per-degree kernels, a flip in one state coefficient moves it by $1/d$ and a flip in a prototype moves it by $1/D$, so we allocate precision by Legendre degree: at two bits
per coefficient this recovers $0.433$ against $0.266$ for uniform allocation.
\end{abstract}


\section{Introduction}

\begin{figure}[t]
\centering
\includegraphics[width=\linewidth]{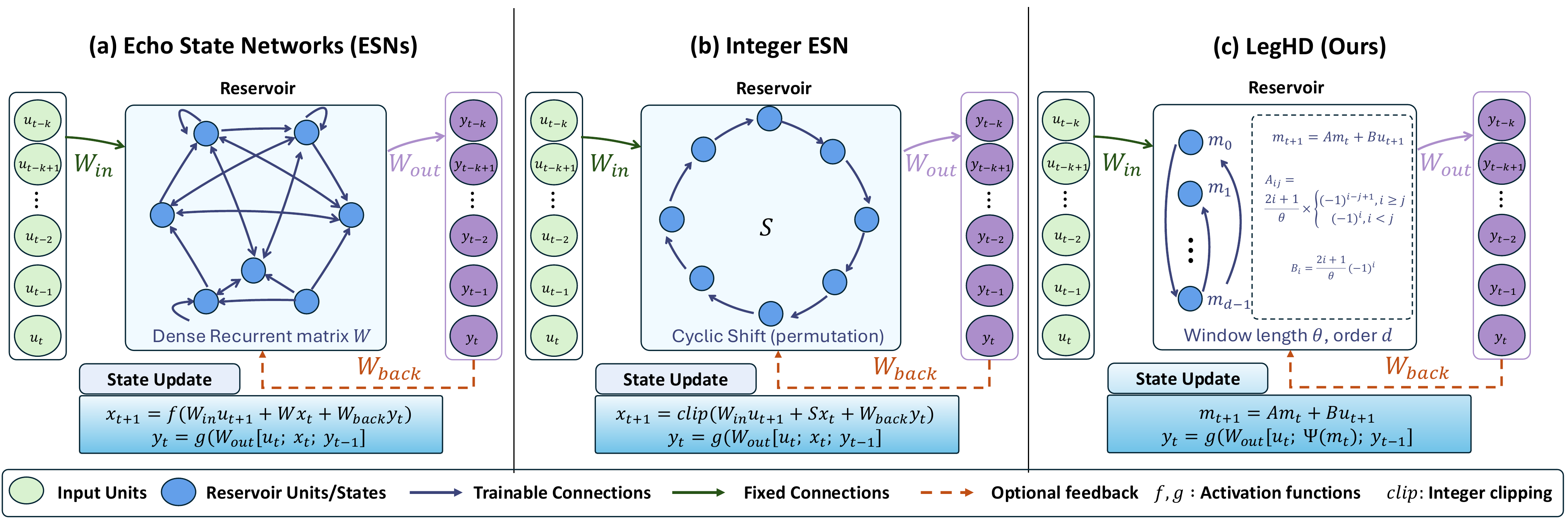}
\caption{Reservoir architectures compared; all three train only the
readout $W_{\mathrm{out}}$. (a) An ESN with a dense random matrix $W$; memory
capacity is bounded by the unit count~\cite{jaeger2001}. (b) intESN with a
cyclic shift $S$ of period $D$; a longer horizon requires a wider state.
(c) \textsc{LegHD} generates $\bar{\mathbf{A}},\bar{\mathbf{B}}$ from
$(\theta,d)$; the horizon is independent of $D$ and no reservoir parameters
are stored.}
\label{fig:teaser}
\vspace{-5mm}
\end{figure}

Classifying a sensor stream on an edge device requires a model that
carries information forward in time. Recurrent networks such as the long
short-term memory (LSTM)~\cite{graves2012long} learn this memory by
backpropagation through time (BPTT), which is impractical on the device and
leaves the deployed model static. Reservoir computing removes the training
by fixing a random recurrence and fitting only a linear
readout~\cite{jaeger2001,maass2002,lukosevicius2009,tevrugt2024}, at two
costs: the trace retains whatever the random dynamics preserve, and the
number of past inputs that remain recoverable is bounded by the number of
units~\cite{jaeger2001}. Its hyperdimensional form, the integer echo state
network (intESN)~\cite{info_esn}, inherits this bound as a cyclic shift of
period $D$, so the vector width has to be chosen for the temporal horizon
and for fault tolerance at the same time (Fig.~\ref{fig:teaser}).

Hyperdimensional computing (HDC) represents items by vectors
several thousand components wide with independent components over a fixed
alphabet~\cite{kanerva2009hyperdimensional,fhrr,evidence_quasi_orthogonal, yun2023hyperdimensional, yun2025missionhd, yun2026neurohash, yun2026qubit},
composed by binding (an elementwise product), bundling (a sum), and
permutation (a cyclic shift). Width buys two properties. Independently drawn
hypervectors are quasi-orthogonal, so a bundle of many items leaves each one
recoverable by similarity search; and a similarity score is a normalized sum
over all components, so under a fixed per-component error rate it
concentrates around its uncorrupted
value~\cite{gorban2018blessing,vershynin2018high}. The second property makes
HDC attractive where low-voltage SRAM, approximate DRAM, and voltage
overscaling make bit flips an operating
condition~\cite{hdc_application_1_fpga,neuralhd,bit_flip_1_rl,bit_flip_2}.
intESN recasts an echo state network (ESN) in this algebra: the recurrent
multiply becomes a cyclic shift of the hypervector and the state is clipped
to a few bits per component; the $n$-gram encodings that precede it compose
a fixed number of permutations~\cite{joshi2016language}.

In this paper, we introduce \textsc{LegHD}, a hyperdimensional
reservoir whose temporal horizon is set independently of its width. Its
reservoir is the delay network of Voelker and
Eliasmith~\cite{voelker2018}, the memory cell of the Legendre Memory Unit
(LMU)~\cite{voelker2019}, which represents a sliding window of the input by
its first $d$ coefficients in the shifted Legendre basis, the least-squares
polynomial approximation of the window; the coefficients follow a linear
recurrence whose matrices are closed-form functions of the window length
$\theta$ and the order $d$. \textsc{LegHD} encodes its $d$-coefficient state into a
hypervector of width $D$ by binding each coefficient to a position
hypervector and bundling, and reads the result out against one prototype
per class accumulated in a single pass. The horizon is then a parameter,
lengthening it adds no storage, and $D$ is set for robustness alone. Because
the $d$-coefficient state has no concentration-of-measure protection,
\textsc{LegHD} allocates numeric precision by Legendre degree, giving
low-order coefficients more bits than the high-order tail.

At matched state width the Legendre basis outperforms the better of
two random bases in all $20$ delayed-recall configurations tested (mean
$+0.144$) and remains above chance at a dependency length of $400$ steps,
where both random bases are at chance from $50$. Clean accuracy moves by
$+0.082$ along $d$ and by $+0.015$ along $D$, and stored-weight bit flips
amplify the influence of $D$ by $2.45\times$. Two bits per coefficient
allocated by Legendre degree recover $0.433$ accuracy against $0.266$ for
uniform allocation. On four real streams \textsc{LegHD} leads the random
reservoirs by $+0.161$ to $+0.385$ (mean $+0.266$) at one untuned setting,
and it obtains the highest balanced accuracy on $11$ of $16$ patients in
per-patient seizure detection.

The contributions of this paper are as follows.

\begin{enumerate}
  \item We propose \textsc{LegHD}, a temporal HDC model whose
    reservoir is the LMU memory cell. Both recurrence matrices are computed
    from the window length and the order, so the reservoir stores no
    parameters; a random ESN stores a weight count that grows with the square
    of its state width.
  \item We show that class prototypes accumulated in a single pass,
    with no least-squares solve and no training
    epochs~\cite{neurips22_hdc_favorite,onlinehd}, suffice for this encoding,
    so the model updates in place on device; the resulting similarity is an
    additive kernel over sliding windows of the signal.
  \item We propose a precision allocation by Legendre degree, in
    which low-order coefficients receive more bits than the high-order tail,
    and show that it recovers most of the full-precision accuracy at one
    quarter of the bits.
\end{enumerate}

\section{Background and Related Work}

\subsection{Temporal encoding in HDC}
A vector symbolic architecture (VSA) supplies three operations on
hypervectors: binding ($\otimes$), bundling ($\oplus$), and a fixed
permutation $\rho$~\cite{kanerva2009hyperdimensional,fhrr}. A sequence is
classically encoded as an $n$-gram,
$\bigotimes_{k=0}^{n-1}\rho^{k}\,\mathbf{e}(u_{t-k})$, where $u_{t-k}$ is the
input $k$ steps in the past, $\mathbf{e}(\cdot)$ maps a quantized input value
to its item-memory hypervector, and $\rho^{k}$ denotes $k$ applications of
the permutation~\cite{joshi2016language}. The reachable context is therefore
fixed by the number $n$ of composed permutations. Integer echo state
networks~\cite{info_esn} instead recast reservoir computing in the same algebra:
the dense recurrent multiply of an ESN~\cite{jaeger2001,lukosevicius2009} becomes
a cyclic shift and the state is clipped to a small integer range, giving a
reservoir with no multipliers. intESN is the closest prior art and our primary
baseline. The two combine the past differently: an $n$-gram
\emph{binds} the permuted encodings, and intESN \emph{bundles} them into a
clipped sum. We benchmark intESN and a classical ESN.

Two properties of that family motivate \textsc{LegHD}. The basis is
\emph{random}, so what is retained is whatever the projection happens to
preserve, with no statement of optimality; and temporal depth is not separately
addressable, since a shift on $D$ registers forgets after $\mathcal{O}(D)$ steps.

\subsection{The LMU memory cell}
The memory cell~\cite{voelker2018,voelker2019} approximates a delay
of length $\theta$ applied to a scalar input $u(t)$ by $d$ coupled ordinary
differential equations (ODEs), $\theta\dot{\mathbf{m}} = \mathbf{A}\mathbf{m}
+ \mathbf{B}u$, where $\mathbf{m}(t)\in\mathbb{R}^{d}$ is the state and
$\mathbf{A}\in\mathbb{R}^{d\times d}$, $\mathbf{B}\in\mathbb{R}^{d}$ are fixed
matrices. The state spans the sliding window of length $\theta$ through the
shifted Legendre polynomials $\mathcal{P}_i$,
\begin{equation}
  u(t-\theta') \approx \sum_{i=0}^{d-1} \mathcal{P}_i\!\left(\tfrac{\theta'}{\theta}\right) m_i(t),
  \qquad 0 \le \theta' \le \theta,
  \label{eq:ldn-recon}
\end{equation}
where $\theta'$ is the delay within the window and $m_i(t)$ is the
$i$-th coefficient. The approximation is optimal in the Pad\'e sense, and for
an input of bandwidth $\omega$ its error is $\mathcal{O}(\theta\omega/d)$.
Discretizing with a zero-order hold (ZOH) at sampling step $\Delta t$ yields
\begin{equation}
  \mathbf{m}_t = \bar{\mathbf{A}}\,\mathbf{m}_{t-1} + \bar{\mathbf{B}}\,u_t ,
  \label{eq:ldn-discrete}
\end{equation}
with $u_t$ the input sample at step $t$. The continuous-time matrices are closed form; for $0 \le i,j \le d-1$,
\begin{equation}
  \mathbf{A}_{ij} = (2i{+}1)\!
  \begin{cases}
    -1 & i < j\\
    (-1)^{\,i-j+1} & i \ge j
  \end{cases},
  \qquad
  \mathbf{B}_{i} = (2i{+}1)(-1)^{i} .
  \label{eq:ldn-AB}
\end{equation}
Every entry is a gain $(2i{+}1)/\theta$ with an alternating sign,
so nothing about the reservoir is learned or stored. The LMU~\cite{voelker2019}
couples this memory to a hidden state trained by BPTT; \textsc{LegHD} keeps the
memory, discards the training, and replaces the learned readout with bundling.
Sarkar et al.~\cite{sarkar2026temporal} also combine a Legendre delay network with hyperdimensional computing for temporal classification. Unlike their feature-extraction pipeline, our \textsc{LegHD} uses the Legendre state as the temporal memory itself, separating temporal capacity from representational width and robustness.

\subsection{Robustness in HDC}
HDC tolerates hardware faults because a similarity score is a
normalized sum over $D$ components: under a fixed per-component error rate the
score concentrates around its uncorrupted value, with a deviation that shrinks
as $D$ grows~\cite{gorban2018blessing,vershynin2018high, yun2026decohd}. This property has
been exploited to run HDC classifiers on low-voltage SRAM, approximate DRAM,
and voltage-overscaled accelerators, where bit flips are an operating
condition~\cite{hdc_application_1_fpga,neuralhd,bit_flip_1_rl,bit_flip_2}.
Prior compaction of HDC classifiers reduces $D$ by pruning, sparsification, or
lower numeric precision~\cite{sparsehd,comphd,quanthd,hdc_classification_1},
and therefore reduces the margin that this concentration provides. Class-axis
compression instead preserves $D$ and reduces the number of stored class
vectors~\cite{yun2026loghd}. \textsc{LegHD} follows the same principle on the
temporal axis: it preserves $D$ for robustness and moves temporal memory into
a state of $d$ coefficients. That state has no comparable redundancy, since a
flip in one of its $d$ coefficients moves the similarity by
$\mathcal{O}(1/d)$ and a flip in one prototype component moves it by
$\mathcal{O}(1/D)$, so its reliability has to be secured by precision
allocation.

\section{The \textsc{LegHD} Model}
\label{sec:method}

\begin{figure*}
    \centering
    \includegraphics[width=\linewidth]{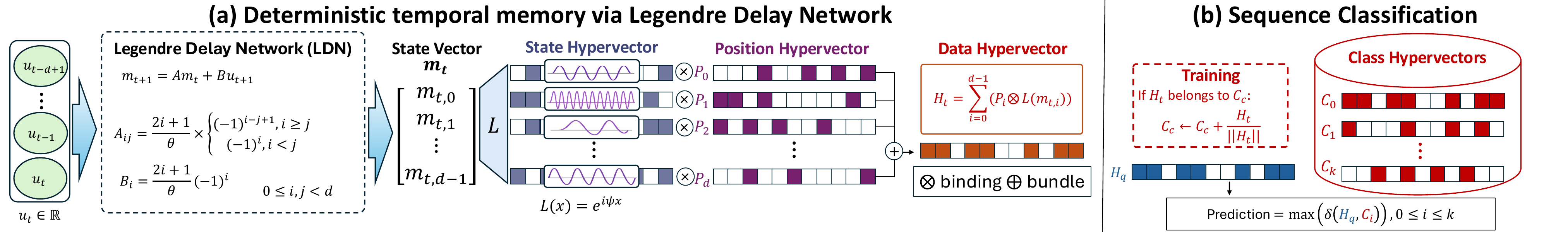}
    \vspace{-8mm}
    \caption{Overview of \textsc{LegHD}. (a) The Legendre delay
    network maps the input stream to the state $\mathbf{m}_t$, whose
    coefficients are bound to position hypervectors $\mathbf{P}_i$ and bundled
    into $\mathbf{H}_t$. (b) Class hypervectors are accumulated in a single
    pass and queried by similarity.}
    \vspace{-4mm}
\label{fig:pipeline}
\end{figure*}

\subsection{Deterministic temporal reservoir}
\textsc{LegHD} uses \eqref{eq:ldn-discrete} as its reservoir. Because
$\bar{\mathbf{A}}$ and $\bar{\mathbf{B}}$ follow from $(d,\theta)$ alone by
\eqref{eq:ldn-AB}, the recurrence is a structured pattern of additions and
the reservoir contributes no stored parameters; a random ESN of the same
width stores $d^2{+}d$. For $F$ input channels the same
$(\bar{\mathbf{A}}, \bar{\mathbf{B}})$ is shared across channels, giving a
state of width $dF$ at unchanged storage. The window $\theta$ is the horizon
and the order $d$ is the resolution within it, with reconstruction error
$\mathcal{O}(\theta\omega/d)$ for an input of bandwidth $\omega$; neither
touches $D$. In practice $\theta$ is set from the sampling rate and the
duration of the phenomenon of interest, and $d$ is then taken from the error
bound.

\subsection{Encoding and readout}
The state is lifted to a hypervector of width $D$ in the Fourier
holographic reduced representation (FHRR)~\cite{fhrr}, whose components are
unit-magnitude phasors, by binding each Legendre coefficient to its own
position hypervector and bundling the results,
\begin{equation}
  \mathbf{H}_t = \bigoplus_{i=0}^{d-1}\Bigl(\mathbf{P}_i \otimes L(m_{t,i})\Bigr),
  \qquad
  L(x) = \exp\!\left(j\,\boldsymbol{\psi}\, x\right),
  \label{eq:encode}
\end{equation}
where $j$ is the imaginary unit,
$\mathbf{P}_i = \exp(j\boldsymbol{\xi}_i)$ is the position hypervector of
coefficient $i$ with phases $\boldsymbol{\xi}_i \in (-\pi,\pi]^{D}$ drawn
uniformly at random once, $\boldsymbol{\psi} \in (-\pi,\pi]^{D}$ is a random
phase vector shared by all coefficients, and $L$ is a fractional power
encoding (FPE) that maps a scalar to a vector of phasors. Binding in FHRR is
elementwise complex multiplication, that is, phase addition, so an entire
encoding is one elementwise phase sum,
$\mathbf{H}_t[k] = \sum_i \exp(j(\xi_{i}[k] + \psi[k]\,m_{t,i}))$ for
component $k = 1,\dots,D$, with no matrix multiply. FPE preserves locality:
nearby states map to hypervectors with high cosine similarity, which is the
property the readout relies on. The structure serves to make the encoder
cheap; with both phase scales tuned it matches a flat random projection to
within noise.

Class prototypes are then accumulated in a single pass,
\begin{equation}
  \mathbf{C}_c \;=\; \frac{\sum_{t \,:\, y_t = c} \mathbf{H}_t}
                          {\bigl\|\sum_{t \,:\, y_t = c} \mathbf{H}_t\bigr\|},
  \qquad
  \hat{y} \;=\; \arg\max_c \; \Re\!\left\langle \mathbf{H}, \mathbf{C}_c \right\rangle ,
  \label{eq:bundle}
\end{equation}
where $y_t \in \{1,\dots,C\}$ is the label of step $t$, $C$ is the
number of classes, $\mathbf{C}_c$ is the prototype of class $c$, and
$\Re\langle\cdot,\cdot\rangle$ is the real part of the Hermitian inner
product. Training involves no ridge solve, no matrix inverse, and no
epochs~\cite{neurips22_hdc_favorite,onlinehd}, so the model is updatable on
device. Algorithm~\ref{alg:leghd} gives the full procedure. Per timestep the
reservoir costs $\mathcal{O}(d^2F)$ additions and the encoder
$\mathcal{O}(dD)$ phase additions; memory is $dF$ state registers, $(d{+}1)D$
codebook phases, and $CD$ prototype elements. Nothing in that budget grows
with $\theta$.

\begin{algorithm}[t]
\caption{\textsc{LegHD}: training and inference}
\label{alg:leghd}
\begin{algorithmic}[1]
\STATE {\bfseries Input:} stream $\{(u_t, y_t)\}$, window $\theta$, order $d$,
       width $D$, classes $C$
\STATE {\bfseries Output:} prototypes $\{\mathbf{C}_c\}_{c=1}^{C}$
\STATE build $\mathbf{A}, \mathbf{B}$ by \eqref{eq:ldn-AB};
       $(\bar{\mathbf{A}}, \bar{\mathbf{B}}) \leftarrow \mathrm{ZOH}(\mathbf{A}, \mathbf{B}, \theta, \Delta t)$
\STATE $\boldsymbol{\xi}_i \sim \mathcal{U}(-\pi,\pi)^{D}$ for $0 \le i \le d-1$;
       $\boldsymbol{\psi} \sim \mathcal{U}(-\pi,\pi)^{D}$;\; $\mathbf{m} \leftarrow \mathbf{0}$
\FOR{$t = 1$ {\bfseries to} $T$}
  \IF{episode boundary}
    \STATE $\mathbf{m} \leftarrow \mathbf{0}$
  \ENDIF
  \STATE $\mathbf{m} \leftarrow \bar{\mathbf{A}}\mathbf{m} + \bar{\mathbf{B}}u_t$
  \STATE $\mathbf{H} \leftarrow \sum_{i} \exp\!\left(j(\boldsymbol{\xi}_i + \boldsymbol{\psi}\, m_i)\right)$
  \IF{$y_t \neq \varnothing$}
    \STATE $\mathbf{C}_{y_t} \leftarrow \mathbf{C}_{y_t} + \mathbf{H}/\|\mathbf{H}\|$
  \ENDIF
\ENDFOR
\STATE $\mathbf{C}_c \leftarrow \mathbf{C}_c / \|\mathbf{C}_c\|$ for all $c$
\STATE \textbf{Inference:} run lines 6--10 on $u_q$, \textbf{return}
       $\arg\max_c \Re\langle \mathbf{H}_q, \mathbf{C}_c\rangle$
\end{algorithmic}
\end{algorithm}

\section{Theoretical analysis}
\label{sec:theory}

This section establishes two properties of the readout that the
experiments rely on. First, the single-pass readout of \eqref{eq:bundle}
performs no regression, and Proposition~\ref{prop:kernel} shows that it
suffices because the similarity of bundled encodings is an additive kernel
over sliding windows of the signal. Second, the same additive structure
determines how a fault in one of the $d$ state coefficients and a fault in
one of the $D$ prototype components propagate to the similarity, which
motivates the precision allocation by Legendre degree.
\subsection{Bundled prototypes as kernel expansions}
\begin{proposition}[Bundled prototypes are compressed kernel expansions]
\label{prop:kernel}
Let $\mathbf{m}_t, \mathbf{m}_s$ be memory-cell states of order $d$ and window
$\theta$ driven by a signal of bandwidth $\omega$, and write
$\Delta_i = m_{t,i} - m_{s,i}$. Then
\begin{enumerate}
  \item[(i)] The shifted Legendre polynomials satisfy
    $\int_0^1 \mathcal{P}_i\mathcal{P}_j = \delta_{ij}/(2i{+}1)$, so the two
    reconstructed windows differ by
    \begin{equation}
      \bigl\|\Delta u\bigr\|_{L^2}^2
        \;=\; \sum_{i=0}^{d-1} \frac{\Delta_i^{2}}{2i+1}
        \;+\; \mathcal{O}(\theta\omega/d) ,
      \label{eq:weighted-dist}
    \end{equation}
    that is, the $1/(2i{+}1)$-weighted squared coefficient
    distance in place of the plain Euclidean norm $\|\boldsymbol{\Delta}\|^2$;
  \item[(ii)] Because \eqref{eq:encode} \emph{bundles} across
    coefficients, the expected similarity is \emph{additive} in the
    per-degree kernels,
    \begin{equation}
      \mathbb{E}\left\langle \mathbf{H}_t, \mathbf{H}_s\right\rangle
        \;=\; \frac{1}{d}\sum_{i=0}^{d-1} k(\Delta_i),
      \qquad
      k(\Delta) = \mathbb{E}_{\psi}\,e^{\,j\psi\Delta},
      \label{eq:additive-kernel}
    \end{equation}
    with $k$ shift-invariant and determined by the distribution of
    $\boldsymbol{\psi}$.
\end{enumerate}
Consequently the similarity in \eqref{eq:bundle} approximates a shift-invariant
\emph{additive} kernel over sliding windows of the signal, and a bundled
prototype $\mathbf{C}_c$ is a Nystr\"om-style compressed kernel expansion over
the windows visited by class $c$~\cite{nyshd,thomas2021theoretical}:
nearest-prototype classification is kernel regression with uniform coefficients.
\end{proposition}

The two weightings disagree. Equation~\eqref{eq:weighted-dist}
carries $1/(2i{+}1)$ and a single shared $\boldsymbol{\psi}$ treats every
degree alike, so the induced similarity over-weights high-order coefficients.
Matching the two would require a per-degree bandwidth
$\psi_i \propto (2i{+}1)^{-1/2}$, which we leave to future work. The same
energy law drives the precision allocation below.

\smallskip
Two consequences matter for the design. First, uniform coefficients are what
makes training a single accumulation; a ridge solve would fit non-uniform
coefficients and can be more accurate, which is the price this readout pays for
being inverse-free and updatable in place. Second, because
\eqref{eq:additive-kernel} is a \emph{sum} over degrees, an error injected into
$m_{t,i}$ perturbs exactly one additive term and leaves the other $d{-}1$
untouched. That localization is what makes a per-degree precision
allocation well posed.

\subsection{Precision by Legendre degree}
\label{sec:reliability}
At large $D$ the similarity score is a normalized sum over $D$
independent components, and concentration of measure bounds its deviation
under a fixed per-component error
rate~\cite{gorban2018blessing,vershynin2018high}. The memory-cell state has no
comparable redundancy. By \eqref{eq:additive-kernel} the similarity is an
average of $d$ per-degree kernels, so a flip in one coefficient $m_i$ moves it
by $\mathcal{O}(1/d)$ and a flip in one prototype component moves it by
$\mathcal{O}(1/D)$. The same average governs Fig.~\ref{fig:fig4}, in which
the flips are applied to the stored prototypes and increasing $d$ degrades
accuracy even though the larger order is the better configuration when clean.
For an input of bandwidth $\omega$, the energy of the Legendre coefficients
decays beyond degree $\theta\omega$; the coefficients above this degree carry
little window energy each, so their kernels remain close to one for every
class and dilute the classification margin by a factor near $1/d$. The noise
that prototype flips inject into the similarity depends on $D$ and the flip
rate $p$ alone, so the diluted margin is overrun first.
The orthogonality of the basis determines the sensitivity of each
coefficient. By orthogonality,
$\int_0^1 \mathcal{P}_i^2 = 1/(2i{+}1)$, so a perturbation $\varepsilon$ in
$m_i$ injects $\varepsilon^2/(2i{+}1)$ of energy into the reconstructed window:
high degrees do less damage per unit error. They also carry less signal, since
for bandwidth $\omega$ the energy in coefficient $i$ decays once
$i \gtrsim \theta\omega$, the same threshold behind the
$\mathcal{O}(\theta\omega/d)$ bound. The coefficients therefore split into a
low-order group holding most of the window's energy and a high-order tail that
refines it.

We exploit that split directly: low-order coefficients receive more
mantissa bits and the tail fewer, with the split at the degree $\theta\omega$.
We evaluate numeric precision only; graded error-correcting-code (ECC)
coverage follows the same ordering and is neither implemented nor measured
here. Quantization and bit-flip rate are varied as independent axes
throughout, since conflating them makes a robustness result
uninterpretable.

\section{Experiments}
\label{sec:exp}

\subsection{Protocol and data}
\label{sec:setup}

The experiments test three claims: the Legendre basis retains longer
dependencies than random bases at equal state width (Fig.~\ref{fig:fig3}),
$(\theta,d)$ and $D$ act as independent axes (Fig.~\ref{fig:fig4}), and
degree-aware precision protects the low-dimensional state
(Fig.~\ref{fig:fig5}). The real streams
(Table~\ref{tab:real}, Figs.~\ref{fig:swec} and~\ref{fig:fig9}) then test
whether these properties transfer when the temporal scale is not known in
advance. A controlled delayed-recall task, following the LMU capacity
setting~\cite{voelker2019}, uses band-limited noise as input and predicts the
four-class quantile bin of $u_{t-\mathrm{lag}}$, so $\mathrm{lag}$ directly
sets the dependency length. Train and test are contiguous in time,
$\theta=\mathrm{lag}$, and reported results are averaged over seeds.
Per-degree quantities use the three-term recurrence for shifted Legendre
polynomials, since the explicit binomial form becomes numerically unstable at
high degree.

The real streams (Table~\ref{tab:datasets}) are processed at their native
sampling rates without pre-windowing. We set
$\theta \approx 1.5\,f_s\tau_{\text{event}}$, where $\tau_{\text{event}}$
denotes the event duration, and evaluate whether this rule transfers across
sampling rates. Splits are identity-disjoint: HAPT and PAMAP2 by subject,
MIT-BIH by the inter-patient DS1/DS2 partition of de Chazal
et al.~\cite{dechazal2004}, and Speech Commands by its speaker-disjoint
lists; SWEC-ETHZ follows its established per-patient protocol and is reported
separately. Speech Commands uses MFCC features at $101$ frames per $1$\,s
clip; PAMAP2 removes invalid orientation channels, forward-fills heart rate,
and excludes subject 109; MIT-BIH uses lead MLII and excludes paced records.
Normalization statistics are fitted on the training split only.

\begin{table}[t]
\caption{Datasets at native rate. ep = episodes, b = beats; other counts
are timesteps.}
\label{tab:datasets}
\centering
\footnotesize
\setlength{\tabcolsep}{3pt}
\begin{tabular}{lrrrrl}
\toprule
Dataset & $f_s$ & $C$ & Train & Test & Split identity \\
\midrule
psMNIST~\cite{le2015} & 1/step & 10 & 50\,000\,ep & 10\,000\,ep & --- \\
Speech Cmd.~\cite{warden2018} & 100\,fps & 12 & 36\,923\,ep & 4\,890\,ep  & speaker \\
HAPT~\cite{reyesortiz2016} & 50\,Hz & 12 & 578\,145    & 237\,469    & subject (21/9) \\
PAMAP2~\cite{reiss2012} & 100\,Hz & 12 & 1\,413\,943 & 250\,096    & subject (6/1/1) \\
MIT-BIH~\cite{moody2001} & 360\,Hz & 5 & 51\,021\,b  & 49\,712\,b  & patient (DS1/DS2) \\
SWEC-ETHZ~\cite{rahimi_ecg_data} & 512\,Hz & 2 & 1\,sz. & $k{-}1$\,sz. & seizure (in-patient) \\
\bottomrule
\end{tabular}
\vspace{-5mm}
\end{table}

\vspace{-1mm}
\subsection{Baselines and fault model}
\vspace{-1mm}

All reservoirs share the same state width $d$, the same encoder,
and the same readout, so every comparison isolates the basis. This setting
favours the baselines: classical intESN permutes the $D$-wide hypervector
itself, which ties its horizon to $D$, whereas here it permutes a $d$-wide
state that is then encoded to $D$ and therefore inherits the same
decoupling. \textbf{intESN}~\cite{info_esn} is the clipped cyclic-shift
recurrence $x_t = \mathrm{clip}(\rho(x_{t-1}) + W_{\!\text{in}}u_t)$, where
$x_t$ is the state, $\rho$ the cyclic shift, $W_{\!\text{in}}$ a random input
projection, and $\mathrm{clip}$ the integer clipping.
\textbf{ESN}~\cite{jaeger2001} is a dense random reservoir with $\tanh$
nonlinearity and spectral radius below one.
\textbf{LSTM}~\cite{graves2012long} is parameter-matched and trained by
BPTT, a training budget that none of the reservoirs use.

Bit flips are injected into the stored model at two sites with
different roles: the $D$-dimensional class prototypes (Fig.~\ref{fig:fig4}),
where concentration of measure applies, and the $d$-coefficient memory-cell
state (Fig.~\ref{fig:fig5}), where it does not. Quantization and flip rate
are varied as independent axes.

\subsection{Temporal depth at matched state width}
For the decoupling to hold, the Legendre basis has to retain
dependencies that a random basis of the same state width loses.
Fig.~\ref{fig:fig3} examines the dependency length at a fixed state width.
Both intESN and the ESN reach chance by $\mathrm{lag}=50$ and remain there,
and a wider state does not restore them; across all five dependency lengths
and four state widths, the Legendre basis outperforms the better random
basis in all $20$ configurations. \textsc{LegHD} degrades gradually and
remains above chance up to $\mathrm{lag}=400$, eight times the horizon of
either random reservoir. The Legendre state retains the least-squares
approximation of the window by construction, so temporal depth is obtained
through $\theta$ and is independent of the width.

The trained LSTM is the strongest model at short dependencies, as
expected of a network fitted by BPTT; it falls below \textsc{LegHD} near
$\mathrm{lag}=50$ and below chance by $\mathrm{lag}=100$. Beyond that point
\textsc{LegHD} is the only method above chance, with no stored reservoir
parameters and no backpropagation. The regime we claim is long dependencies
without training.

\subsection{Are $(\theta,d)$ and $D$ separate axes?}
\begin{figure*}[t]
\begin{minipage}[b]{0.245\textwidth}
  \centering
  \includegraphics[width=\linewidth]{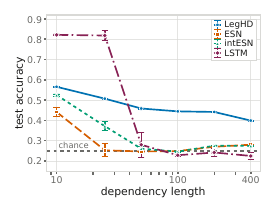}
  \vspace{-9mm}
  \caption{Test accuracy against dependency length at matched
  state width.}
  \label{fig:fig3}
\end{minipage}\hfill
\begin{minipage}[b]{0.735\textwidth}
  \centering
  \includegraphics[width=\linewidth]{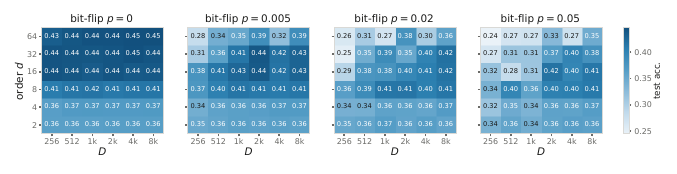}
  \vspace{-9mm}
  \caption{Test accuracy over order $d$ and width $D$ at four
  prototype bit-flip rates $p$ (8 seeds). Clean accuracy follows $d$; under
  flips it rises with $D$.}
  \label{fig:fig4}
\end{minipage}
\vspace{-8mm}
\end{figure*}

The decoupling claim requires that clean accuracy respond to the
order and that robustness respond to the width. Fig.~\ref{fig:fig4}
investigates both jointly under four bit-flip rates applied to the stored
prototypes. Under clean conditions accuracy is governed by $d$ alone: moving
along a column changes it by roughly $0.08$, and a $32\times$ change in $D$
along a row changes it by less than $0.02$. Once flips are injected, $D$
begins to contribute, amplifying its clean influence by approximately
$2.5\times$ at the highest rate shown. $(\theta,d)$ determines what is
retained and $D$ determines how well it survives corruption, which is the
decoupling this paper claims.

The same figure exposes the cost of a large order: under noise the
largest orders degrade the most. The similarity of
\eqref{eq:additive-kernel} averages $d$ per-degree kernels, and the
coefficients above the degree $\theta\omega$ carry little window energy each,
so their kernels remain close to one for every class and dilute the
classification margin by a factor near $1/d$, while the noise that prototype
flips add depends only on $D$ and $p$. The high-order tail therefore lowers
accuracy under noise and contributes almost no signal, which motivates the
graded allocation evaluated next.

\subsection{Graded precision}
\begin{figure}[t]
\centering
\includegraphics[width=\columnwidth]{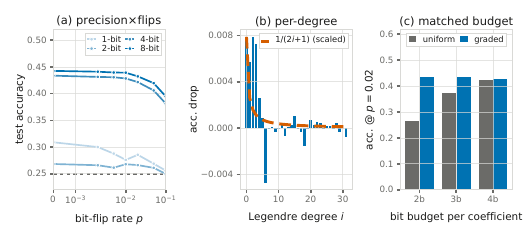}
\vspace{-9mm}
\caption{Memory-cell state reliability. (a) Uniform precision
under bit flips. (b) Drop from corrupting one Legendre degree, against
$1/(2i{+}1)$. (c) Uniform and graded allocation at matched budget,
$p=0.02$.}
\label{fig:fig5}
\vspace{-4mm}
\end{figure}

A precision allocation by degree is useful only if uniform
precision fails at the bit budgets of interest. Fig.~\ref{fig:fig5} corrupts
the memory-cell state itself. Under uniform quantization
(Fig.~\ref{fig:fig5}(a)), accuracy holds at $4$ and $8$ bits across the full
range of flip rates and collapses at $1$ to $2$ bits per coefficient. At two
bits per coefficient (Fig.~\ref{fig:fig5}(c)) a uniform allocation remains
near chance, and the graded allocation, which spends the bits on the
low-order coefficients and discards the high-order tail, recovers $0.433$
against $0.266$, within a hundredth of full 8-bit storage at one quarter of
the bits; the gain persists across the three budgets tested and narrows as
the budget increases.

Fig.~\ref{fig:fig5}(b) corrupts one coefficient at a time and
orders the degrees as the $1/(2i{+}1)$ law predicts, with degree $0$ the most
sensitive and the tail nearly insensitive. Two caveats apply: no single
coefficient is individually critical at $d=32$, so the allocation gain arises
from the aggregate of many degrees, and at this scale the energy law cannot
be distinguished from the simpler observation that low-order coefficients
carry larger magnitudes under a fixed-point grid. The delayed-recall task is
designed to make dependency length controllable, so its absolute accuracies
are modest by construction; the real streams exhibit the same ordering at
recognition-level accuracies.

\vspace{-2mm}
\subsection{Application study: the real streams}
\vspace{-1mm}
\label{sec:real}
The real streams test whether the same ordering holds when the
temporal scale has to be inferred from the sampling rate and the event
duration. Every entry in Table~\ref{tab:real} and Fig.~\ref{fig:fig9} uses
one untuned configuration, $d=16$, $D=4096$, and
$\theta = 1.5\,f_s\tau_{\text{event}}$ counted in samples (frames for Speech
Commands, steps for psMNIST), with one seed, at most 40k decision points and
4000 episodes per split, and no per-dataset search. The SWEC row reports
balanced accuracy against a chance floor of $0.5$ under a within-patient
seizure split and is excluded from the mean. \textsc{LegHD} outperforms both
random reservoirs on all four identity-split streams, by a mean margin of
$+0.266$, and the margin grows with the required horizon: it is largest on
Speech Commands, where the target spans a $150$-frame window and both random
reservoirs remain close to the majority-class floor, and smallest on HAPT and
PAMAP2, whose horizons are shorter. This is the coupling between width and
horizon observed on real data: at a fixed width a permutation-based trace
cannot reach far enough into the past, and the width itself is the wrong
parameter to correct it.

Fig.~\ref{fig:fig9} extends the comparison over $\theta$, $d$, and
$D$ and reproduces the pattern of Fig.~\ref{fig:fig4} on real signals:
\textsc{LegHD} leads at every order, and $D$ leaves clean accuracy unchanged
while raising accuracy under stored-weight bit flips. MIT-BIH was evaluated
under the same protocol and is omitted from Table~\ref{tab:real} because its
$9{:}1$ class prior makes plain accuracy uninformative for an equal-weight
prototype readout; \textsc{LegHD} is well above chance in balanced accuracy,
and the minority beat classes remain difficult for a readout with uniform
coefficients, for which a class-weighted or trained readout is left to
future work.

\begin{table}[t]
\caption{Test accuracy on the real streams ($d{=}16$, $D{=}4096$,
$\theta = 1.5\,f_s\tau_{\mathrm{event}}$). $\Delta$: \textsc{LegHD} minus the
better random reservoir. $^\dagger$Balanced accuracy, excluded from the
mean.}
\vspace{-3mm}
\label{tab:real}
\centering
\footnotesize
\setlength{\tabcolsep}{3.5pt}
\begin{tabular}{lrrrrrr}
\toprule
Dataset & $\theta$ & Major. & \textsc{LegHD} & intESN & ESN & $\Delta$ \\
\midrule
Speech Cmd. & 150 & 0.0882 & \textbf{0.5317} & 0.1470 & 0.1370 & $+0.385$ \\
psMNIST     & 1176 & 0.1143 & \textbf{0.5090} & 0.2268 & 0.1812 & $+0.282$ \\
HAPT        & 96 & 0.1637 & \textbf{0.7939} & 0.5566 & 0.5429 & $+0.237$ \\
PAMAP2      & 384 & 0.1527 & \textbf{0.8485} & 0.6803 & 0.6871 & $+0.161$ \\
\midrule
SWEC-iEEG$^\dagger$ & 768 & 0.500 & \textbf{0.7140} & 0.6560 & 0.6740 & $+0.040$ \\
\midrule
mean $\Delta$ & & & & & & $+0.266$ \\
\bottomrule
\end{tabular}
\vspace{-6mm}
\end{table}

\vspace{-2mm}
\subsection{Clinical stream: per-patient seizure detection}
\begin{figure}[t]
\centering
\includegraphics[width=\columnwidth]{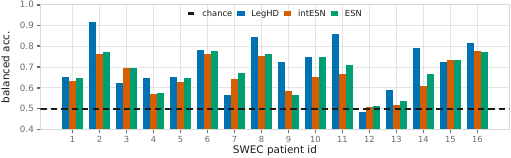}
\vspace{-6mm}
\caption{SWEC-ETHZ iEEG: balanced accuracy per patient, trained
on the first seizure and tested on the rest ($d{=}16$, $D{=}4096$); the
dashed line is chance. Patient ids follow the SWEC
release~\cite{rahimi_ecg_data}.}
\label{fig:swec}
\vspace{-6mm}
\end{figure}

\vspace{-2mm}
\label{sec:swec}
Table~\ref{tab:real} splits by identity; clinical deployment
instead fits a detector per patient. On SWEC-ETHZ short-term intracranial
EEG (iEEG)~\cite{rahimi_ecg_data} ($16$ patients, $512$\,Hz), at the same
untuned $d{=}16$ and $D{=}4096$, \textsc{LegHD} obtains the highest balanced
accuracy on $11$ of $16$ patients when trained on a single seizure
(Fig.~\ref{fig:swec}), and on $13$ of $16$ under leave-one-seizure-out
training. The advantage arises from specificity: \textsc{LegHD} raises fewer
false alarms at a slightly lower detection rate, which is the preferred
direction for an always-on implanted monitor.

\begin{figure}[t]
\centering
\includegraphics[width=\columnwidth]{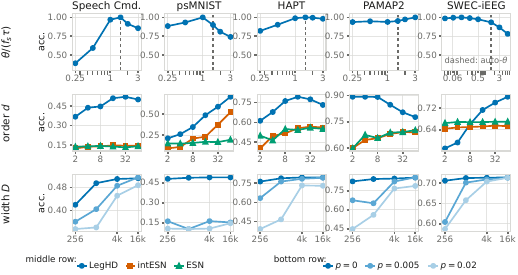}
\vspace{-6mm}
\caption{Accuracy against $\theta$ (top; dashed:
$1.5\,f_s\tau_{\mathrm{event}}$), $d$ (middle), and $D$ under bit flips
(bottom) on the real streams; SWEC in balanced accuracy.}
\label{fig:fig9}
\vspace{-6mm}
\end{figure}

Two observations qualify this result. With one training seizure
per patient the per-patient margins are marginally significant, and one
patient remains below chance for every reservoir, so the single-seizure
protocol should be read as indicative. The $\theta$ dependence in
Fig.~\ref{fig:fig9} also shows that the seizure-length heuristic
overestimates the useful window: the optimum lies near one eighth of a
second, where the margin over the random bases widens further, so the
relevant temporal scale is the morphology of individual discharges, and
$\theta$ recovers it directly because it is an interpretable window length.

\vspace{-2mm}
\subsection{Hardware efficiency and horizon scaling}
\vspace{-1mm}

\label{sec:hw}

We evaluate the temporal-reservoir datapath using FP32 arithmetic
operators synthesized in a TSMC 28-nm CMOS process at 1\,GHz.
For the exact ZOH recurrence with scalar input, an order-$d$
\textsc{LegHD} state update requires $d^2+d$ multipliers and
$d^2$ adders. As shown in Table~\ref{tab:hw}, the real-stream
configuration $d=16$ occupies 0.665\,mm$^2$ and consumes
0.520\,nJ per state update, while the $d=32$ configuration used
for delayed recall requires 2.614\,mm$^2$ and 2.046\,nJ.
Importantly, these costs depend on the Legendre order $d$, not
the temporal window $\theta$: changing $\theta$ modifies only
the recurrence coefficients and therefore extends the represented
horizon without increasing the state width or arithmetic datapath.

\begin{table}[t]
\caption{FP32 LegHD hardware efficiency in TSMC
28\,nm at 1\,GHz with one state update per cycle. Energy is
reported per state update.}
\vspace{-3mm}
\label{tab:hw}
\centering
\small
\resizebox{\linewidth}{!}{
\begin{tabular}{cccccc}
\toprule
Order $d$ & Mult. & Add. &
Area (mm$^2$) & Power (W) &
Energy/update (nJ) \\
\midrule
4  & 20   & 16   & 0.0458 & 0.0358 & 0.0358 \\
8  & 72   & 64   & 0.1718 & 0.1345 & 0.1345 \\
16 & 272  & 256  & 0.6648 & 0.5202 & 0.5202 \\
32 & 1056 & 1024 & 2.6139 & 2.0455 & 2.0455 \\
64 & 4160 & 4096 & 10.3654 & 8.1113 & 8.1113 \\
\bottomrule
\end{tabular}
}
\vspace{-7mm}
\end{table}
\vspace{-3mm}
\section{Discussion and Conclusion}
\vspace{-3mm}
\label{sec:conclusion}

We presented \textsc{LegHD}, which decouples temporal memory from representational width by replacing permutation-based recurrence with the closed-form memory of an LMU. This allows $(\theta,d)$ to control the temporal horizon while $D$ governs representational robustness, with no stored reservoir parameters and only single-pass prototype updates. Experiments consistently support this separation: the Legendre basis retains longer dependencies than random reservoirs at matched state width, larger $D$ mainly improves robustness to stored-weight faults, and degree-aware precision allocation recovers most of the full-precision performance at a reduced bit budget. Across real streams, the same ordering persists, particularly on tasks with longer temporal horizons. \textsc{LegHD} therefore targets long-horizon, training-free learning on edge hardware, while its main trade-off is peak accuracy: trained recurrent models remain stronger on short dependencies, and learned readouts can outperform single-pass bundling at the cost of additional training and update complexity.
\vspace{-3mm}
\section*{Acknowledgements}
\vspace{-3mm}
This work was supported in part by the DARPA Young Faculty Award, the National Science Foundation (NSF) under Grants \#2127780, \#2319198, \#2321840, \#2312517, and \#2235472, the Semiconductor Research Corporation (SRC), the Office of Naval Research through the Young Investigator Program Award, and Grants \#N00014-21-1-2225 and N00014-24-1-2547, Army Research Office Grant \#W911NF2410360. Additionally, support was provided by the Air Force Office of Scientific Research under Award \#FA9550-22-1-0253.

\bibliographystyle{IEEEtran}
\bibliography{refs}

\end{document}